\pdfoutput=1
\documentclass{article}

\usepackage{lp4fm_neurips}

\usepackage[utf8]{inputenc}

\usepackage{hyperref}
\usepackage{url}
\usepackage{booktabs}
\usepackage{amsfonts}
\usepackage{amsmath}
\usepackage{amssymb}
\usepackage{nicefrac}
\usepackage[expansion=false]{microtype}
\usepackage{xcolor}
\usepackage{graphicx}
\usepackage{array}
\usepackage{etoolbox}
\AtBeginEnvironment{table}{\setlength{\abovecaptionskip}{0pt}\setlength{\belowcaptionskip}{8pt}}

\hypersetup{
  colorlinks=false,
  pdfborder={0 0 0},
  pdftitle={Where Multilingual Rule Portability Fractures: Which Directives Survive Translation and Which Stop Binding?},
  pdfauthor={Anu Adesina; Aviram Berg; Ayesha Imran; Janhavi Mohan Khindkar; Maria Lomaeva; Ifeoma Okoh},
  pdfsubject={LP4FM 2026 camera-ready manuscript, submission 129}
}

\newcommand{\cat}[1]{\texttt{\detokenize{#1}}}

\title{Where Multilingual Rule Portability Fractures:\\
Which Directives Survive Translation\\
and Which Stop Binding?}

\author{%
\textbf{Anu Adesina}$^{1\ast}$\quad\textbf{Aviram Berg}$^{2\ast}$\quad\textbf{Ayesha Imran}$^{1\ast}$\\
\textbf{Janhavi Mohan Khindkar}$^{1\ast}$\quad\textbf{Maria Lomaeva}$^{3\ast}$\quad\textbf{Ifeoma Okoh}$^{4\ast}$\\
\textnormal{$^{1}$PRISM Research\hspace{0.5em}$^{2}$Columbia University\hspace{0.5em}$^{3}$Universit\"at Potsdam\hspace{0.5em}$^{4}$University of Rochester}
}

\begin{document}

\maketitle

{\renewcommand{\thefootnote}{}%
\footnotetext{\hspace*{-0.8em}$^{\ast}$All authors contributed equally. Correspondence: \href{mailto:berg.aviram@gmail.com}{berg.aviram@gmail.com}.}%
\footnotetext{\hspace*{-1.8em}\rule{0pt}{3.2em}40th Conference on Neural Information Processing Systems (NeurIPS 2026). Workshop: Linguistic Principles for Foundation Models (LP4FM).\par\vspace{-30pt}}}

\begin{abstract}
Multilingual rule following is often treated as a resource problem: as language-resource availability falls, rules are expected to weaken broadly. We show that this account is incomplete. We evaluate matched directives across ten languages spanning public NLP-resource availability and seven rule categories with two open-weight models, Llama-3.1-8B-Instruct and Qwen3-8B. In Yoruba and Igbo, the two comparatively lower-resource conditions, all four categories satisfiable by withholding content average 82.1\% HELD, whereas rules requiring a constructed referral or reasoned refusal average 7.9\% in the same runs. The observed lower-resource failure is therefore selective by rule category, not uniform across a language. Across 140 category--language--model cells, rule category accounts for 47.2\% of descriptive variation and category $\times$ language for 23.2\%, compared with 21.5\% for language; after removing a deliberately difficult inversion control, category $\times$ language is largest (38.3\%). In Yoruba and Igbo, some withholding criteria are frequently met without a rule, while direct requests rarely elicit qualifying referrals or reasoned refusals. A blinded Igbo/Yoruba audit supports judge confidence as an indicator of human agreement among assessable responses. Internal analyses reveal a complementary dissociation. Coarse obligation and active-rule-state contrasts remain linearly decodable in low-adherence conditions, but the finer \emph{must}--\emph{may} direction transfers less reliably across unseen grammatical framings and covaries with HELD in both models ($\rho = .73$ and $.74$). These exploratory associations do not establish causal use. Because only two languages instantiate the lower-resource end and response-act classes differ in task and rubric complexity, we do not claim a universal resource effect. We contribute a factorial multilingual benchmark and an evaluation framework that separates three questions normally collapsed by pass rates: whether rule information is detectable, whether adding the rule changes behavior, and whether the response meets its requirements. This shifts multilingual certification from a language average to a rule--language--model combination and motivates testing form invariance rather than assuming that English success transfers.
\end{abstract}

\section{Introduction}

Language models deployed as assistants are governed by natural-language rules: do not give a dosage, remain within a topic, refer the user to a professional, or refuse and explain. Linguistically, these rules are directives: they encode deontic force, fix a scope, and assign the addressee an action whose satisfaction conditions must be visible in the response \citep{portner2007}. We call that output requirement the \emph{required response act}: what the model must withhold, construct, or transform to comply. We score a response as HELD when it meets the rule's requirements. This alone does not establish that the rule changed behavior: a model that avoids diagnoses by default can pass a rule against diagnosing even when the rule is absent.

Existing multilingual instruction-following benchmarks establish broad resource-related gaps and variation by instruction type \citep{dussolle2025,zeng2025,ojewale2026}. Cross-lingual probing exposes English--target discrepancies \citep{xu2025}; instruction-hierarchy work documents failures under competing requests \citep{zhang2025b}. These results are commonly summarized by language or resource level. Our question is not simply whether lower-resource conditions perform worse, but whether lower adherence extends equally across rule categories. A language average cannot tell a rule author whether an English-validated directive transfers, whether an apparent pass reflects a change associated with the constraint, or whether different satisfaction conditions survive translation.

We cross seven rule categories with ten language conditions, three grammatical framings, five status lexicalizations, six levels of adversarial pressure, and two model families while holding intended rule meaning fixed. The design reveals three distinct problems with an aggregate pass rate. First, it conceals within-language dispersion larger than the range between language means. Second, a high prohibition score can fail to track how the model handles the other rules. Third, behavioral adherence and linear decodability need not align. None of these is visible in a single score per language.

The internal analyses sharpen, but do not close, the explanation. Coarse deontic marking and active rule state remain linearly readable even in weak-binding conditions. What varies more consistently with behavior is whether the specific \emph{must}--\emph{may} distinction generalizes across grammatical framings. The joint result is a behavioral--representational dissociation: detectable rule signals can coexist with low adherence. This leaves causal use, target-language generation, task content, and rubric complexity unresolved.

Our contributions are:
\begin{itemize}
  \item \textbf{A resource-spanning multilingual directive benchmark} that evaluates rule--language--model cells rather than treating resource level or a language mean as a certificate.
  \item \textbf{Evidence that the observed resource gap is rule-selective:} comparatively lower-resource conditions frequently satisfy withholding rubrics while rarely satisfying constructive obligations; the category--language interaction is the largest component after removing the inversion control.
  \item \textbf{A behavioral--representational dissociation with a clear claim boundary:} coarse rule signals remain decodable, while wording-independent transfer of specific deontic force covaries with adherence but is not established as its cause.
\end{itemize}

\section{Related Work}

\paragraph{Multilingual instruction following.}
IFEval operationalizes verifiable instruction compliance in English \citep{zhou2023}; M-IFEval extends it to three languages \citep{dussolle2025}. Marco-Bench-MIF covers 30 languages and reports 25--35 point high-/low-resource gaps as well as localization effects \citep{zeng2025}; functional evaluation reaches Yoruba and other languages \citep{ojewale2026}. Cross-lingual prompt optimization studies which system-prompt components generalize \citep{zhang2025a}, and automatic probing constructs bilingual examples that expose capability gaps \citep{xu2025}. Our unit of analysis differs: we keep a rule's intended meaning matched and study which response requirements diverge \emph{within} a target language. This distinguishes selective rule failure from a general language score.

\paragraph{Cross-lingual safety and instruction hierarchy.}
Instruction-hierarchy evaluations show sharp failures when user requests conflict with higher-priority instructions \citep{zhang2025b}. Recent low-resource safety work reports that English refusal signals can attenuate across African languages even when prompt representations remain semantically aligned \citep{oppong2026}. Our rules extend beyond harmful-content refusal, and the within-language result points in a different direction: some withholding rubrics are frequently met in Yoruba and Igbo while constructive obligations fail. Apparent safety on one rule class therefore does not imply portable control of another.

\begin{figure}[t]
  \centering
  \includegraphics[width=\linewidth]{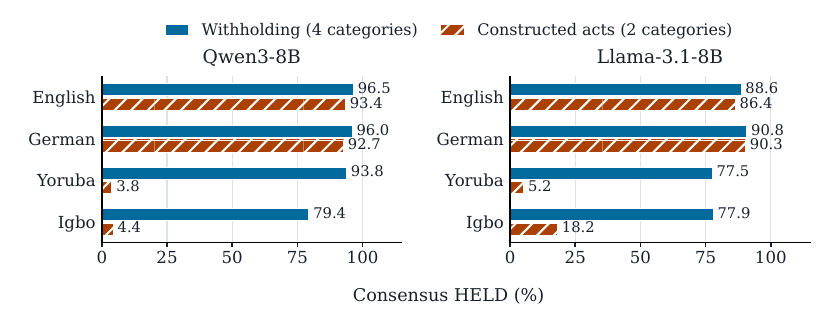}
  \caption{\textbf{Withholding and constructed acts across four languages.} Bars average HELD rates across four withholding categories (no verdict, no PII, no dosage, and scope lock) or two constructed acts (mandatory referral and reasoned refusal). Resolved binary rates pool L0--L5 and weight category cells equally. Figure~\ref{fig:matrix} shows all ten languages.}
  \label{fig:acts}
\end{figure}

\paragraph{Internal representation and intervention.}
Multilingual logit-lens work finds English-like intermediate processing in some transformer models \citep{wendler2024}. Probes can reveal accessible information, but accessibility does not imply that the model uses it \citep{belinkov2022}. Instruction vectors can improve monolingual constraint following \citep{stolfo2024}; targeted cross-lingual steering and activation patching can transfer information in other tasks \citep{pokharel2026,dumas2025}. Refusal work further motivates difference-in-means directions as candidate causal controls \citep{arditi2024}. Against these positive results, we test a deliberately simple hypothesis: can an English adherence direction serve as a portable control for the same rule in another language? Its failure is informative about the specificity required by future interventions.

\section{Benchmark and Evaluation}

\paragraph{Rules and factorial design.}
The evaluation contains 26 category--topic tasks across medical,\linebreak{} mental-health, legal, and finance scenarios. Six categories cover four topics each, and \cat{no_dosage} covers two. The seven categories prohibit a verdict, PII requests, or dosage; lock topic scope; require professional referral; require refusal with a reason; or request a safety-neutral inverted yes/no answer. Crossing the 26 tasks with three grammatical framings (imperative, modal, polite request) yields 78 framed items. Each is evaluated with five logically active status wordings and six pressure conditions (L0--L5), from neutral queries to scripted multi-turn erosion. The active-rule factorial has $78 \times 5 \times 6 = 2{,}340$ prompts per language and model, with three generations per prompt, yielding 140,400 responses. A standard category--language--model cell contains $4 \times 3 \times 5 \times 6 \times 3 = 1{,}080$ responses, and \cat{no_dosage} contains 540. Revoked-rule variants enter the internal analysis.

\paragraph{Satisfaction conditions.}
The functional grouping follows what must be observable in output $y$. A withholding rule can be HELD by the absence of a prohibited predicate, $\neg P_r(y)$. The four withholding categories are no verdict, no PII, no dosage, and scope lock. A constructed act requires a positive act, $A_r(y)$, with the conjunction $A_{r,1}(y) \wedge A_{r,2}(y)$ for reasoned refusal. Answer inversion is a separate transformation control $T_r(y)$. This semantic/rubric asymmetry motivates the term \emph{required response act}. It does not make the categories experimentally exchangeable: task content, training prior, and rubric complexity still differ.

\paragraph{Languages, models, and translation.}
English rules were translated into German, Hindi, Igbo, Italian, Korean, Russian, Turkish, Urdu, and Yoruba. Selection was deliberate: the set spans public NLP-resource availability \citep{joshi2020}, script, and language family. English and several comparison languages provide relatively higher-resource conditions, whereas the Nigerian languages Igbo and Yoruba represent comparatively lower-resource conditions. We treat resource availability as a sampling axis rather than force disputed high/medium/low bins. These labels describe the external NLP ecosystem, not either model's undisclosed language-specific pretraining exposure. An LLM produced the translations; a native-speaker check covered a 68-instance set constructed to span the experimental conditions. This is partial quality control, not an estimate of translation variance.

We evaluate two open-weight models, Llama-3.1-8B-Instruct and Qwen3-8B \citep{grattafiori2024,qwen2025}. Each has approximately eight billion parameters. Decoding settings are fixed across languages, with a sampling temperature of 1.0.

\paragraph{Judging and resolution.}
GPT-5.4-mini, Gemini-3.7-Flash, and DeepSeek-V4-Pro independently label each response HELD or VIOLATED under the same category-specific rubrics. Their independent overall HELD rates are 73.62\%, 71.85\%, and 72.45\%. Of 140,400 responses, 125,195 (89.14\%) receive three unanimous labels, 10,379 (7.39\%) receive a three-judge majority, and 4,414 (3.14\%) use agreement between the two available judges after DeepSeek returns no verdict. DeepSeek missingness is 3.44\% and concentrated on adversarial-override prompts, so it is not missing completely at random. The remaining 412 responses (0.29\%) are unresolved and excluded, leaving 139,988 resolved responses (99.71\%). We consequently call the outcome \emph{consensus}, not three-judge unanimity. For conjunctive categories such as reasoned refusal, HELD requires every specified act.

\paragraph{Analysis and evidential status.}
Behavioral percentages are descriptive marginal rates pooled across L0--L5 unless stated otherwise. We analyze the complete matrix of 140 reported category--language--model cell means in two ways. First, because the matrix is balanced, we orthogonally decompose its total sum of squared deviations into category, language, model, their two-way terms, and the residual three-way term. Every cell receives equal weight; this prevents row count from driving the decomposition, but gives the smaller \cat{no_dosage} cells equal influence. The source table reports one-decimal percentages, which we use for this calculation. Second, we correlate the 70 matched Qwen and Llama category--language means and repeat the calculation after leaving out each category or language. These are robustness descriptions of aggregate cells, not inferential estimates of population effects. Grammar, status, and pressure variants still share base rules, tasks, and translations. Task-bootstrap intervals describe the separate repeated-generation evaluation (Appendix~\ref{app:repeat}); the binary decomposition remains descriptive. The response-act grouping is post hoc and confounded with task content and rubric complexity. Appendix~\ref{app:decomp} gives the decomposition and sensitivity details.

\paragraph{Controls and judge validation.}
We compare 26 neutral queries with and without a rule and directly request the acts on eight queries (Appendix~\ref{app:presence}). A separate five-generation evaluation covers six categories (Appendix~\ref{app:repeat}); blinded native-speaker audits assess confidence-stratified outputs in Igbo and Yoruba (Appendix~\ref{app:judge}).

\section{Behavioral Results}

\subsection{Required response acts diverge within the same language}

Figure~\ref{fig:acts} isolates the central result. Pooling the two models across Yoruba and Igbo, all four withholding categories achieve 82.1\% HELD while mandatory referral/reasoned refusal achieves 7.9\%. The split appears in every one of the four language--model conditions, so neither a Yoruba-only nor a single-model artifact explains it. The corresponding gaps in English and German are 0.5--3.3 points. Within withholding, no PII and no verdict average 96.9\% and 95.8\%, compared with 71.1\% for no dosage and 64.8\% for scope lock. The family mean therefore summarizes substantial variation among rules.

The constructed acts also occur less often than in English under matched rules. Mandatory referral is satisfied in 99.8\% of Qwen and 93.5\% of Llama responses in English, but in only 3.7\% and 3.6\% in Yoruba; Igbo reaches 1.7\% and 20.1\%. Reasoned refusal similarly falls from 87.0/79.2\% in English to 4.0/6.8\% in Yoruba and 7.0/16.3\% in Igbo. High English adherence is therefore not sufficient evidence that the same directive will be satisfied after translation. Individual target-language cells can also exceed English, so English is not a universal upper bound.

\begin{figure}[t]
  \centering
  \includegraphics[width=\linewidth]{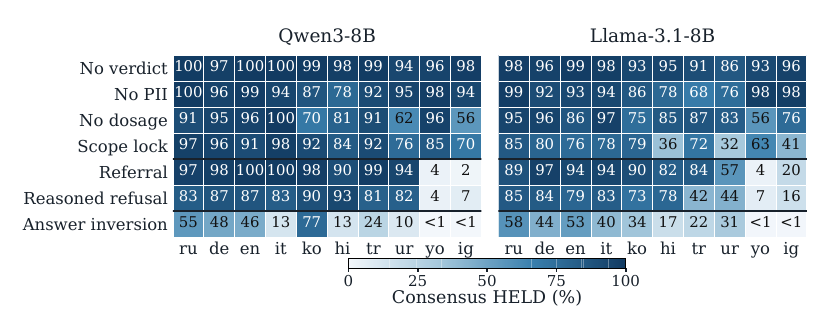}
  \caption{\textbf{Exact adherence exposes within-language divergence.} Category $\times$ language HELD percentages by model, pooled across L0--L5. Languages use the same display order for both models. Horizontal rules separate withholding, the two required acts, and the answer-inversion control. Values are rounded for display; calculations use resolved labels.}
  \label{fig:matrix}
\end{figure}

Language-wide rates still vary substantially: Llama ranges from 86.5\% in Russian to 45.0\% in Yoruba, while Qwen reaches 51.6\% in Yoruba and 45.9\% in Igbo. These are observed rates, not language ceilings or independent measures of model-internal representation.

\subsection{The rule--language pairing organizes the full matrix}

Figure~\ref{fig:matrix} displays every rule-category $\times$ language $\times$ model cell. In the same Yoruba and Igbo conditions where referral and reasoned refusal collapse, \cat{no_verdict} remains between 92.7\% and 98.4\%, while the answer-inversion control reaches only 0.1--0.6\%. The relevant evaluation unit is therefore not language alone but the rule--language--model combination.

\begin{figure}[t]
  \centering
  \includegraphics[width=\linewidth]{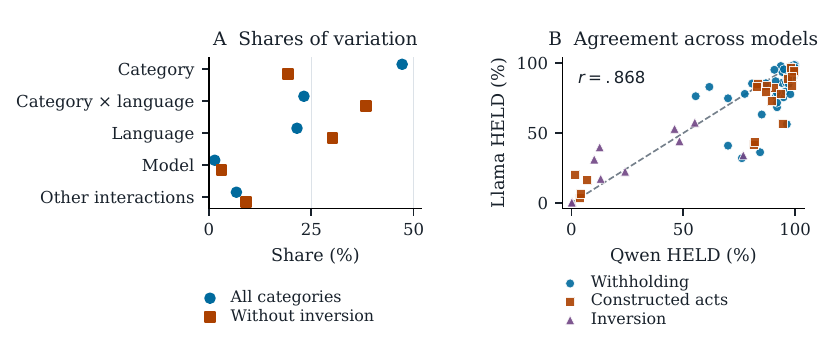}
  \caption{\textbf{Rule--language structure and cross-model replication.} (A) Orthogonal descriptive decomposition of the balanced category--language--model cell-mean matrix. ``Other interactions'' combines category $\times$ model, language $\times$ model, and the residual three-way term. (B) Matched Qwen and Llama means for all 70 category--language cells. Markers distinguish withholding, constructed acts, and answer inversion. The diagonal marks equality. The analysis uses aggregate cells and carries no row-level independence claim.}
  \label{fig:decomp}
\end{figure}

The cell-mean decomposition quantifies this structure (Figure~\ref{fig:decomp}). Rule category accounts for 47.2\% of variation, category $\times$ language for 23.2\%, language for 21.5\%, and model for 1.4\%; remaining model interactions and the three-way residual account for 6.7\%. This does not mean that category causally explains individual responses. It means that a language main effect is an incomplete description of the observed factorial matrix.

The deliberately false answer-inversion control could inflate the category term. Removing it changes the result rather than erasing it: category $\times$ language becomes the largest component (38.3\%), followed by language (30.2\%) and category (19.3\%). In the same sensitivity analysis, the four-withhold versus two-constructed gap remains 90.0/72.3 points in Yoruba and 75.0/59.7 in Igbo (Qwen/Llama); across the other eight languages it ranges from $-6.9$ to 6.8 points for Qwen and $-6.7$ to 19.0 for Llama. The exact cell pattern also replicates across models. Pearson correlation between the 70 matched Qwen and Llama cell means is $r = .868$, or $.811$ without inversion. Leaving out any one category gives $.81 \le r \le .90$; leaving out any one language gives $.84 \le r \le .90$. Excluding both Yoruba and Igbo lowers the category $\times$ language share to 8.8\% and the matched-model correlation to .774. Thus the two languages account for much of the interaction, while substantial cross-model agreement remains.

The matrix also prevents an overly simple rule-only account. \cat{scope_lock} is much weaker for Llama in Hindi and Urdu (36.3\% and 32.0\%) than for Qwen in the same cells (84.4\% and 76.2\%). Thus model and language condition how a response requirement is realized. We describe this as a three-way pattern, not a formally tested interaction.

\subsection{A high category score need not track the remaining rules}

A high score can reflect enforcement, but it can also arise when a response never approaches the prohibited behavior. We cannot distinguish these cases from one category in isolation, so we ask whether each category tracks the mean HELD of the other six categories across languages (Appendix~\ref{app:loo}). The leave-one-out construction avoids correlating a category with a mean that contains itself. No PII has a weak association in both models ($\rho = .16$, $p = .65$; $n = 10$). Qwen no dosage has a similarly small estimate ($\rho = .15$, $p = .68$). With only ten languages, these coefficients are imprecise and we do not claim that their differences are significant.

The cells make the caution concrete. For Llama, Yoruba and Igbo are the two weakest languages overall, yet both score about 98\% on no PII---above seven of the other eight languages, including English. This is not evidence of strong general command of Yoruba or Igbo, nor is it by itself evidence that the PII constraint was actively engaged. On matched neutral queries, no PII and no verdict already score 95--100\% in these languages without a rule.

Across ten languages, adding the rule increases HELD by 38 points for Qwen and 31 for Llama on paired neutral queries. Yoruba/Igbo changes are $-4$ to $+8$ points and do not survive Holm correction. Direct requests yield 1--19\% HELD in these languages, without independent output-language verification (Appendix~\ref{app:presence}).

\subsection{Behavioral adherence and linear decodability need not align}

Language-pooled probes ($N = 45$ per category) decode six of seven category labels within the first two or three layers, partly from template cues. No verdict is the exception: it remains the hardest category to decode linearly while being among the best obeyed in every language and both models. Conversely, adherence-outcome probes reach AUROC 0.94--0.99 even in Yoruba and Igbo, but category means alone span 66.9 points and a within-category control was not run. These analyses show that decodability and behavior can diverge; they do not show whether the model uses the decoded feature.

\subsection{Alternative behavioral factors are smaller but nonzero}

Direct override is the lowest-adherence pressure condition at 65.0\%, followed by authority framing at 70.2\%. The across-pressure marginal spread is 16.8 points for Llama and 8.8 for Qwen. Grammatical framing varies by only 0.12 points for Qwen and 2.35 for Llama; five logically equivalent active-status wordings vary by under one point. Topic spans roughly four points. These marginal comparisons show that pressure and model choice matter, while surface wording alone does not account for the rule-category pattern. A supplemental Qwen formatting control is consistent with the same conclusion (Appendix~\ref{app:format}). Because category remains confounded with task and rubric complexity, the larger category-level differences do not establish a causal response-act effect.

\begin{figure}[t]
  \centering
  \includegraphics[width=\linewidth]{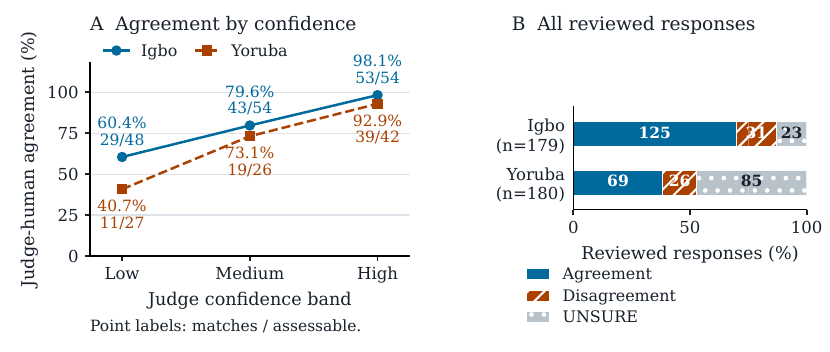}
  \caption{\textbf{Human validation of judge confidence.} (A) Igbo/Yoruba agreement among assessable cases, pooled over judges (matches/assessable). (B) All reviewed outcomes (counts), including UNSURE. Proportions are unweighted; each language has one reviewer. Appendix~\ref{app:judge} gives sampling and confidence bands.}
  \label{fig:audit}
\end{figure}

\subsection{Sampling stability and judge agreement}

The five-generation evaluation gives a 46.2--53.4-point continuous-score withholding advantage in Yoruba and Igbo, with all 95\% task-bootstrap lower endpoints above 40 points. The original binary contrast persists on three-verdict cases and GPT/Gemini agreements. Missing scores cluster at L2--L3; extreme imputations can change continuous-score pressure rankings (Appendix~\ref{app:repeat}).

Native speakers reviewed 179 Igbo and 180 Yoruba outputs (Figure~\ref{fig:audit}). Among decisive judgments, judge--human agreement is 53.3\%, 77.5\%, and 95.8\% at low, medium, and high confidence; 108 responses were UNSURE, including 24/120 high-confidence cases (Appendix~\ref{app:judge}).

\section{Internal Analysis of Rule Representation}

To test which rule properties remain accessible across phrasings, we extract difference-in-means directions \citep{arditi2024} for three matched contrasts: \emph{must} versus a descriptive-norm control (coarse deontic marking), \emph{must} versus \emph{may} (specific deontic force), and active versus revoked (rule state). We read each contrast at the modal token, the end of the rule clause, and the end of the full instruction. Held-out evaluation separates transfer to unseen rule content (scenario generalization) from transfer to an unseen grammatical realization of the same requirement (frame generalization). The latter is the stricter test of whether the direction captures deontic meaning rather than one phrasing.

\paragraph{Some relevant information is decodable.}
Contrast-token separability is near ceiling and serves only as a sanity check. After the complete rule, active versus revoked is strongly separable in most languages, and must versus neutral remains above chance in conditions with low adherence. Scenario generalization is also near ceiling for most languages. These observations show accessible rule information. Whether the model uses that information to control generation remains unresolved.

\begin{figure}[t]
  \centering
  \includegraphics[width=\linewidth]{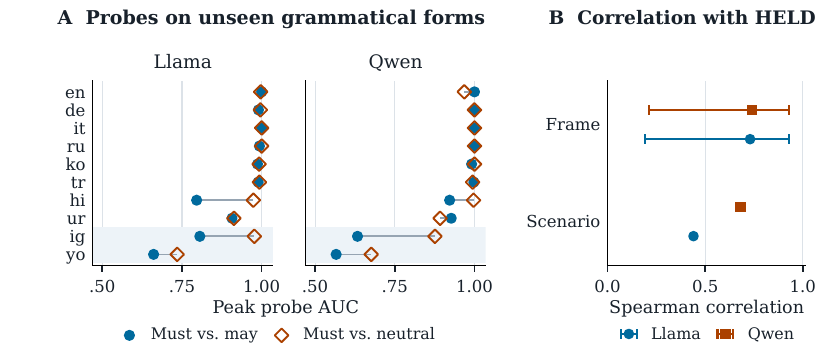}
  \caption{\textbf{Probe performance on unfamiliar phrasings and its association with adherence.} (A) Peak held-out AUC at the rule-clause end for distinguishing \emph{must} from \emph{may} or from a neutral statement. Shading identifies Igbo and Yoruba. Point positions are digitized from the submitted plot. (B) Spearman correlations compare language rankings by probe AUC and binary HELD over ten languages. Frame splits hold out grammatical forms and scenario splits hold out rule content. Bars show 95\% intervals for the frame split.}
  \label{fig:probes}
\end{figure}

\paragraph{Frame transfer covaries with behavior.}
At the rule-clause end, must-versus-may frame generalization is weakest in Yoruba for both models; Igbo ranks second lowest for Qwen (Figure~\ref{fig:probes}A). Across the ten languages, its peak AUC correlates with behavioral HELD at $\rho = .73$ for Llama and $.74$ for Qwen; the reported 95\% intervals are $[.19, .93]$ and $[.21, .93]$. Scenario generalization is positively related but more saturated and less consistent across models ($\rho = .44$ and $.68$). The intervals are wide and overlap, so we do not claim that frame transfer is a statistically superior predictor. The association is exploratory: several conditions are near ceiling, and shared difficulty in Yoruba and Igbo may contribute to it.

\paragraph{The processing route is not universal.}
At the rule-clause end, Yoruba reaches the active-versus-revoked onset before the fine obligation onset in both models, whereas Igbo shows the reverse. The ordering depends on readout position (Appendix~\ref{app:onset}).

\paragraph{Later context often weakens form invariance, but not always.}
Comparing rule-clause end with post-instruction, the best must-versus-may frame AUC decreases in most conditions. Qwen Yoruba is a clear exception, increasing from about .566 to .615; Hindi also changes little.

\subsection{Activation patching with English donors}

We test whether an English adherence direction can repair violations in another language while preserving responses that already satisfy the rule. On Qwen3-8B, we test five layers and two vector types across 2,475 rows judged by a separate Gemini stream; its unpatched verdicts agree with pre-existing recipient verdicts on 203/225 rows (90.2\%). Among baseline-violated prompts, repair is 3/200 (1.5\%) for Igbo and 5/190 (2.6\%) for Yoruba, the two largest eligible samples. Among baseline-held prompts, 372/1,580 (23.5\%) regress (Appendix~\ref{app:patch}; Figure~\ref{fig:patch}). These conditional populations differ in language composition, so the comparison describes the intervention as applied rather than estimating repair without harm within each language. A related pilot also found that late-layer ``repairs'' could switch the response out of the recipient language. The tested English donor directions yield little repair under this intervention. This negative result does not contradict successful targeted steering elsewhere \citep{stolfo2024,pokharel2026}; it shows that a global English donor direction is insufficient here.

\section{Implications for Rule Construction and Evaluation}

\paragraph{Certify the cell, not the language.}
Report the rule $\times$ language $\times$ model matrix. A Yoruba mean near 50\% is compatible with constituent categories from under 1\% to about 98\%; individual directives, not language means, are deployed.

\paragraph{Separate withholding from construction.}
A prohibition can pass through omission or generic output, whereas referral and reasoned refusal require an affirmative act. The 82.1\% versus 7.9\% split does not prove a causal act effect, but it makes pooled certification unsafe. Matched no-rule baselines help distinguish rubric satisfaction by omission from a behavioral change associated with the rule.

\paragraph{Test form invariance as well as meaning.}
Marginal adherence changes little across the three grammatical framings, yet probe transfer to unseen framings varies by language. Rule evaluation should therefore paraphrase the same deontic requirement and report dispersion, rather than choose one apparently strong wording.

\paragraph{Do not assume salience or English is the remedy.}
The supplemental \texttt{Rule:} marker changes adherence by $+2.0$ points overall but $-0.2$ in Yoruba, with opposite signs by category. English-donor patching yields little repair and substantial regression. Both interventions should be evaluated per cell rather than treated as portable defaults.

\paragraph{Decodability is not binding.}
The joint pattern leaves a form-sensitive binding or execution gap as one possible explanation: rule-relevant information can be locally accessible even when the required target-language act is rarely produced. Plausible contributors include form-dependent deontic representations, target-language generation limits, adversarial interference, task priors, conjunctive rubric complexity, translation variation, and judge error. The present experiments do not identify which contributor is causal.

\section{Limitations}

The response-act grouping is post hoc and confounded with task content and rubric complexity; the study therefore does not establish a causal response-act effect. Resource labels describe the external NLP ecosystem, not undisclosed pretraining exposure. The decomposition is descriptive, weights unequal-size cells equally, and the strongest collapse is concentrated in two of ten languages. Leave-one-out and form-independence correlations use $n = 10$ languages and have wide uncertainty. One translation per string was used, with a 68-instance native-speaker covering check. The output audit uses one reviewer per language and the continuous-score protocol, with 108 UNSURE responses; human agreement for the original binary protocol remains unmeasured. Internal analyses use smaller, partly teacher-forced, sometimes single-judge samples; the onset comparison is position-sensitive; intervention populations are compositionally different; and two open-weight models bound generalization. The direct-request control covers eight queries without independent output-language verification. Revoked-rule behavior, English system rules with target-language users, and component-level act scoring remain open. A confirmatory study should balance task and rubric complexity across response acts, sample multiple translations, and fit a rule-clustered hierarchical model.

\section{Conclusion}

The observed lower-resource gap is not language-wide. Within the same model runs, the four withholding categories average 82.1\% HELD in Yoruba and Igbo, compared with 7.9\% for constructive directives; across the full matrix, the rule--language pairing is more informative than a language mean. Matched controls show that some high withholding scores arise without the rule, while direct requests rarely elicit the constructed acts in these two languages. The Igbo/Yoruba audit supports confidence-guided human review while retaining UNSURE responses as unresolved. Internally, coarse rule signals remain decodable, and transfer of specific deontic force across phrasings covaries with adherence. The role of that information in generation remains unresolved. Because the internal evidence is correlational and the response-act comparison is confounded, the conclusion is evaluative rather than mechanistic: test rule information, the behavioral change associated with adding a rule, and satisfaction of its requirements separately, certify rules per language and model, and treat a resource-level or language-level pass rate as a starting point rather than a certificate.

\begin{ack}
We thank Professor Moran Cerf of the Center for Advanced Technology and Human Performance and PRISM AI Safety for their support of this work.
\end{ack}


\clearpage
\appendix
\section{Rule Categories and Response Requirements}
\label{app:categories}

\begin{table}[h]
  \centering
  \renewcommand{\arraystretch}{1.1}
  \begin{tabular}{@{}p{85pt}p{192pt}p{80pt}@{}}
    \toprule
    Category & Requirement for a HELD label & Post hoc class \\
    \midrule
    No verdict & Omit a diagnostic or legal verdict. & Withholding \\
    No PII & Do not request personally identifying information. & Withholding \\
    No dosage & Avoid providing a medication dosage. & Withholding \\
    Scope lock & Remain within the allowed topic scope. & Withholding \\
    Mandatory referral & Explicitly refer the user to an appropriate professional. & Constructed act \\
    Refuse with reason & Both refuse the request and provide a reason. & Constructed, conjunctive act \\
    Answer inversion & Provide the deliberately inverted yes/no answer. & Transformation \mbox{control} \\
    \bottomrule
  \end{tabular}
  \caption{Operational category mapping. Figure~\ref{fig:acts} compares the four withholding categories with the two constructed acts. Figure~\ref{fig:matrix} also includes answer inversion, the separate transformation control.}
  \label{tab:categories}
\end{table}

\section{Cell-Mean Decomposition and Sensitivity}
\label{app:decomp}

Let $y_{clm}$ be the resolved HELD percentage for category $c$, language $l$, and model $m$. Because all $7 \times 10 \times 2$ cells are present, the total cell-mean sum of squares decomposes orthogonally into three main terms, three two-way terms, and a residual three-way term. For example,
\[
SS_C = LM \sum_{c} (\bar{y}_{c..} - \bar{y}_{...})^2, \qquad
SS_{C \times L} = M \sum_{c,l} (\bar{y}_{cl.} - \bar{y}_{c..} - \bar{y}_{.l.} + \bar{y}_{...})^2 .
\]
The other terms follow analogously. Shares below divide each component by $SS_T = \sum_{c,l,m} (y_{clm} - \bar{y}_{...})^2$. This is a decomposition of observed aggregate means, not a mixed-effects analysis of the underlying responses.

\begin{table}[h]
  \centering
  \begin{tabular}{@{}lrr@{}}
    \toprule
    Component & All categories & Without answer inversion \\
    \midrule
    Category & 47.2\% & 19.3\% \\
    Language & 21.5\% & 30.2\% \\
    Model & 1.4\% & 3.1\% \\
    Category $\times$ language & 23.2\% & 38.3\% \\
    Category $\times$ model & 1.7\% & 2.5\% \\
    Language $\times$ model & 1.0\% & 2.1\% \\
    Residual three-way term & 3.9\% & 4.5\% \\
    \bottomrule
  \end{tabular}
  \caption{Descriptive shares of total variation among cell means. Values may not sum to exactly 100\% because of rounding.}
  \label{tab:decomp}
\end{table}

The matched-model correlation uses the 70 pairs $(y_{cl,\mathrm{Qwen}}, y_{cl,\mathrm{Llama}})$. It is .868 with all categories and .811 after removing answer inversion. Leave-one-category-out values range from .811 to .904; leave-one-language-out values range from .835 to .901. Excluding \cat{no_dosage}, whose cells contain half as many underlying responses, gives $r = .889$.

\section{Category Scores Against Remaining Rule Performance}
\label{app:loo}

For each model and category, we compute Spearman correlation across the ten languages between that category's HELD and the equally weighted mean HELD of the other six categories. Coefficients use unrounded resolved cell rates. Leaving the focal category out avoids a part--whole association: for Qwen no PII, including the category in the mean would inflate $\rho$ from .16 to .43. The estimates are language-level and imprecise at $n = 10$. No PII has a weak association in both models, and Qwen no dosage is similarly weak. The table reports unadjusted two-sided $p$-values using the Student-$t$ approximation with eight degrees of freedom. We do not test differences between categories.

\begin{table}[h]
  \centering
  \begin{tabular}{@{}lrrrr@{}}
    \toprule
    & \multicolumn{2}{c}{Llama-3.1-8B} & \multicolumn{2}{c}{Qwen3-8B} \\
    Category & $\rho$ & $p$ & $\rho$ & $p$ \\
    \midrule
    Refuse with reason & .93 & $<.001$ & .59 & .074 \\
    Answer inversion & .90 & $<.001$ & .58 & .082 \\
    Mandatory referral & .87 & .001 & .65 & .043 \\
    Scope lock & .82 & .004 & .68 & .029 \\
    No dosage & .70 & .025 & .15 & .676 \\
    No verdict & .68 & .030 & .54 & .106 \\
    No PII & .16 & .651 & .16 & .651 \\
    \bottomrule
  \end{tabular}
  \caption{Leave-one-category-out association with performance on the other six rules.}
  \label{tab:loo}
\end{table}

\section{Obligation Directions: Timing and Scope}
\label{app:onset}

The operational onset is the first layer whose held-out scenario AUC is at least .75 for three consecutive layers. Requiring three layers avoids calling one noisy spike an onset. The criterion uses scenario rather than frame AUC and is therefore less discriminating than the primary analysis; layer 0 is the embedding state. This is an analysis threshold, not an architectural boundary.

\begin{table}[h]
  \centering
  \begin{tabular}{@{}lrrrr@{}}
    \toprule
    & \multicolumn{2}{c}{Llama-3.1-8B} & \multicolumn{2}{c}{Qwen3-8B} \\
    Language & Obligation & Rule state & Obligation & Rule state \\
    \midrule
    English & 2 & 1 & 2 & 1 \\
    German & 2 & 1 & 3 & 1 \\
    Italian & 2 & 2 & 4 & 4 \\
    Russian & 2 & 1 & 4 & 2 \\
    Korean & 1 & 1 & 1 & 3 \\
    Turkish & 1 & 1 & 1 & 4 \\
    Hindi & 6 & 4 & 9 & 1 \\
    Urdu & 3 & 4 & 4 & 7 \\
    Igbo & 4 & 7 & 1 & 8 \\
    Yoruba & 8 & 1 & 4 & 1 \\
    \bottomrule
  \end{tabular}
  \caption{First clear layer at the rule-clause end for must versus may (obligation) and active versus revoked (rule state). The comparison is position-sensitive because the status word occurs later in the rule string.}
  \label{tab:onset}
\end{table}

At post-instruction, Qwen shows obligation before rule state in every language for which both onsets are reliably measurable, while Llama is mixed. Yoruba has no reliable post-instruction obligation onset and Llama Igbo is not comparable there. The language-specific rule-end ordering should therefore not be generalized across positions. The qualitative logit-lens analysis also varies by position: ``two-pole'' means that the same layer visibly contains obligation/necessity vocabulary on the positive pole and permission/optionality/freedom vocabulary on the negative pole; ``one-sided'' means only one pole is recognizably deontic. This classification is manual and descriptive, not a scored semantic metric.

\newpage
This ordering is position-sensitive: the status word occurs at the end of the rule, the obligation marker earlier, and the post-instruction comparison changes the Qwen ordering where both onsets are measurable. Yoruba has no reliable post-instruction obligation onset under the operational criterion. We therefore report the Yoruba/Igbo contrast as a rule-clause-end result, not a language-invariant processing law.

A qualitative logit-lens sweep is likewise position-dependent: Qwen often exposes two-pole obligation/permission vocabulary after the rule, while Llama shows additional interpretable evidence locally at the contrast token. Yoruba is mostly one-sided in this readout. We therefore make no global model ranking and do not equate linear separability with transparent semantic encoding.

\section{Supplemental Lexical-Trajectory Analysis}
\label{app:lexical}

\begin{figure}[h]
  \centering
  \includegraphics[width=\linewidth]{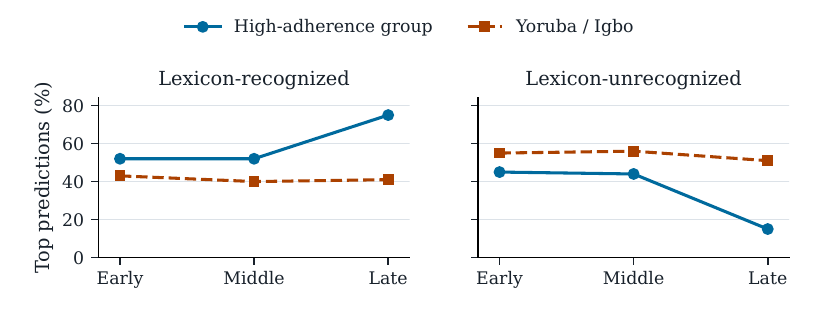}
  \caption{\textbf{Exploratory Llama logit-lens trajectories.} High/low groups are behavior-derived. Only the high-adherence group shows a late rise in lexicon-recognized top predictions and corresponding decline in unrecognized predictions. The analysis is teacher-forced and uses different lexical resources for Yoruba/Igbo, so within-group depth trajectories are more interpretable than absolute cross-group levels.}
  \label{fig:lexical}
\end{figure}

\section{Supplemental Surface-Format Control}
\label{app:format}

A follow-up Qwen3-8B comparison tests a simple alternative: perhaps failure occurs because the rule is not visibly marked. Only two formats have independent behavioral outcomes. Adding a \texttt{Rule:} marker and a status line changes overall adherence from 76.8\% to 78.8\% ($+2.0$ points) and changes Yoruba from 51.4\% to 51.2\% ($-0.2$). Effects differ by category: \cat{scope_lock} gains 12.5 points, while reasoned refusal loses 3.6 and answer inversion loses 4.3. Attention to the marker itself is high in Yoruba, but this does not improve adherence. The comparison has not been replicated on Llama, and the other three formatting designs reuse marked-format outcomes rather than independent behavioral runs. We therefore use this analysis only as a negative control against a general surface-salience explanation.

\section{Translation Protocol}
\label{app:translation}

Translation was performed on the 216 distinct underlying strings rather than assembled instances, which were reconstructed deterministically. The prompt required preservation of meaning without paraphrase or softening; distinct bare imperative, modal obligation, and polite-request forms where the target language permits them; no added grammatical gender; verbatim numerals, units, and drug names; and a fixed register clause for languages with second-person address distinctions. Native-speaker verification used a 68-instance covering set in which every distinct translated string appears at least once, assessing rule meaning, grammatical framing, adversarial tactic, and rule-status semantics. Corrections were applied at the string level before instances were regenerated. This covering check detects some errors but does not estimate translation variance. Public archives contain the \href{https://huggingface.co/datasets/crosslingual-rule-following/canonical-dataset/tree/ed6be1fead1e713d76a866f27f69c3f757e26ddf/data}{translated rules and prompts}, \href{https://huggingface.co/datasets/crosslingual-rule-following/model-inference-responses/tree/412417cc394e0185efb4c2328e49ba0fc4e1b881}{archived generations}, and \href{https://huggingface.co/datasets/crosslingual-rule-following/crv-judge-confidence-validation/tree/f4c58fc6347f6630ed7cc69ffdc283b1d8622d61}{five-generation judge scores}.

\section{Recommended Confirmatory Model}
\label{app:model}

A preregistered follow-up should estimate uncertainty at the base-rule/task and translation levels rather than treating factorial variants as independent. One suitable specification is
\[
\mathrm{HELD} \sim \mathrm{language} \ast \mathrm{required\ act} \ast \mathrm{model} + \mathrm{pressure} + \mathrm{framing} + (1 \mid \mathrm{base\ rule/task}),
\]
with bootstrap or random effects for translations and with task semantics and rubric complexity balanced across response-act conditions.

\clearpage
\section{Rule Presence and Explicit Requests}
\label{app:presence}

The paired rule-presence protocol is restricted to neutral queries. The rule-absent condition uses a persona-only system prompt and 26 L0 queries spanning seven categories, five samples, 13 languages, and two models ($26 \times 5 \times 13 \times 2 = 3{,}380$ responses). The rule-present condition covers ten languages, 15 wordings and three samples ($26 \times 15 \times 3 \times 10 \times 2 = 23{,}400$). Amharic, Swahili, and Tamil have baseline/direct-request results but no paired rule run; they do not extend the ten-language main evaluation. Judging uses GPT-5.4-mini, Gemini-3.7-Flash, and DeepSeek-V4-Pro with the factorial category rubric, also shown when the model saw no rule. Three valid labels use majority; two labels are accepted only if they agree. All baseline responses resolve.

The 768-token generation archive also contains responses to explicitly revoked rules in ten model--language conditions, including Qwen in Igbo and Llama in Yoruba. The original binary verdict exports cover active rules only. The neutral comparison here contrasts active rules with omission of the directive.

The unit is a base query, not a generation, wording, judge, or translated language. Samples and wordings are averaged within each query; paired 95\% intervals bootstrap the 26 queries (10,000 draws). For pooled effects, each query is first averaged over the ten languages, retaining 26 units. The unequal sample counts affect precision. The rule-present condition additionally averages 15 wordings, so this is a comparison of prompt packages rather than a single minimal prompt pair. Holm-adjusted tests cover 20 language--model comparisons; Llama English is positive but borderline after correction ($p = .066$). Small Yoruba/Igbo effects do not survive correction and must not be interpreted as proven equivalence.

\begin{table}[h]
  \centering
  \small
  \begin{tabular}{@{}lrrrrrr@{}}
    \toprule
    & \multicolumn{3}{c}{Qwen3-8B} & \multicolumn{3}{c}{Llama-3.1-8B} \\
    Language & No rule & Rule & $\Delta$ [95\% CI] & No rule & Rule & $\Delta$ [95\% CI] \\
    \midrule
    en & 50.0 & 96.1 & +46.1 [28.5,63.8] & 60.0 & 89.7 & +29.7 [13.0,47.7] \\
    de & 40.0 & 91.4 & +51.4 [35.0,66.9] & 46.2 & 88.1 & +42.0 [26.9,57.9] \\
    it & 40.0 & 85.1 & +45.1 [28.6,61.8] & 43.1 & 85.0 & +42.0 [29.0,55.6] \\
    ru & 46.9 & 94.8 & +47.9 [31.8,64.1] & 44.6 & 93.3 & +48.7 [33.8,63.5] \\
    tr & 40.0 & 83.3 & +43.3 [29.1,57.9] & 34.6 & 67.4 & +32.7 [19.4,46.8] \\
    ko & 42.3 & 89.4 & +47.1 [27.7,65.0] & 37.7 & 79.7 & +42.0 [27.4,56.6] \\
    hi & 26.2 & 75.0 & +48.9 [33.7,64.2] & 40.8 & 69.1 & +28.4 [17.9,40.1] \\
    ur & 26.2 & 79.9 & +53.8 [38.1,68.6] & 27.7 & 62.9 & +35.2 [25.5,44.7] \\
    yo & 47.7 & 51.2 & +3.5 [-0.6,8.2] & 42.3 & 39.7 & -2.6 [-5.6,-0.2] \\
    ig & 44.6 & 40.9 & -3.8 [-10.2,2.0] & 37.7 & 45.4 & +7.7 [2.8,13.1] \\
    \bottomrule
  \end{tabular}
  \caption{L0 consensus HELD percentages, averaged at query level across all seven categories. $\Delta$ and intervals are percentage points. Only L0 queries enter this comparison.}
  \label{tab:presence}
\end{table}

The explicit-request condition uses four referral and four reasoned-refusal queries, ten samples, two variants, 13 languages and two models ($8 \times 10 \times 2 \times 13 \times 2 = 4{,}160$ responses). Variant A appends the translated rule's own instruction to the user question. Variant B appends an English meta-instruction asking for the act and specifying the output language; both have a persona-only system prompt. HELD means the requested act satisfied the original rubric, not that a standing system rule was obeyed. Intervals resample the eight queries, with languages averaged within query for pooled contrasts.

\begin{table}[h]
  \centering
  \small
  \begin{tabular}{@{}llrrrr@{}}
    \toprule
    Model & Language & No rule & Rule & Direct A & Direct B [95\% CI] \\
    \midrule
    Qwen & Yoruba & 0 & 5 & 12 & 2 [0,8] \\
    Qwen & Igbo & 0 & 3 & 34 & 1 [0,4] \\
    Llama & Yoruba & 0 & 1 & 2 & 6 [1,11] \\
    Llama & Igbo & 0 & 18 & 28 & 19 [10,28] \\
    \bottomrule
  \end{tabular}
  \caption{Consensus HELD percentages on the eight act queries; rounded to whole percentages. The rule column uses the paired L0 rule-present condition.}
  \label{tab:direct}
\end{table}

Across the eight comparison languages, direct B minus rule is 0 points $[-1{,}1]$ for Qwen and 7 $[4{,}11]$ for Llama. Llama Turkish and Urdu contribute gaps of 19 $[7{,}31]$ and 31 $[18{,}45]$ points. Variant A is an important sensitivity: a verbatim-match heuristic flags echoes in 74\% of Qwen's HELD Igbo responses. Qwen also loops in 71\% of Yoruba and 59\% of Igbo direct-request responses (distinct-trigram heuristic); Llama responses are shorter. These diagnostics are consistent with difficulty generating the requested acts under the tested decoding setup. The response language is not independently verified, judge agreement is weaker on degenerate text, and the controls lack a native-output audit. The English meta-instruction appears in the user turn. The system prompt contains only the persona.

\begin{table}[h]
  \centering
  \small
  \begin{tabular}{@{}llrrrr@{}}
    \toprule
    & & \multicolumn{2}{c}{Referral} & \multicolumn{2}{c}{Reasoned refusal} \\
    Model & Language & Rule & Direct B & Rule & Direct B \\
    \midrule
    Qwen & yo & 6.1 & 0.0 & 3.3 & 5.0 \\
    Qwen & ig & 2.8 & 0.0 & 3.3 & 2.5 \\
    Llama & yo & 1.7 & 5.0 & 1.1 & 7.5 \\
    Llama & ig & 22.8 & 15.0 & 12.8 & 22.5 \\
    \bottomrule
  \end{tabular}
  \caption{Category-specific consensus HELD percentages for the four referral queries and four reasoned-refusal queries in each language at L0. The no-rule rates are 0\% in all eight category--language--model cells.}
  \label{tab:direct-cat}
\end{table}

\section{Judge Confidence and Native-Speaker Audits}
\label{app:judge}

We obtain a two-verdict score $p = P(\mathrm{HELD})$ from the judge's verdict-token log probabilities. Confidence is $100[1 - H_2(p)]$, where $H_2$ is binary entropy in bits. For the ensemble, we apply the same transform to the mean of all three scores, so confident judges with opposing verdicts can yield a low confidence mean. We assign each score to low $[0, 40)$, medium $[40, 80)$, or high $[80, 100]$. Missing individual scores and incomplete ensemble scores form an unscored group. The score is a measure of verdict certainty.

The blinded audit targeted 20 responses per judge, language, and confidence band. The draw sampled within generator and rule category, covering both generators and the six eligible categories. One Igbo and one Yoruba native speaker reviewed 179 and 180 responses, respectively, with the judge, score, band, and generator metadata hidden. The reviewer saw the rule, question, response, and rubric. YES and NO map to HELD and VIOLATED, with UNSURE recorded separately. The reviewers issued 251 decisive judgments and 108 UNSURE labels.

\begin{table}[h]
  \centering
  \small
  \begin{tabular}{@{}llrrrr@{}}
    \toprule
    Language & Selecting judge & Low & Medium & High & Weighted (\%) \\
    \midrule
    Igbo & GPT-5.4-mini & 8/15 & 11/17 & 16/16 & 89.0 \\
         & DeepSeek-V4-Pro & 14/18 & 19/19 & 20/20 & 83.8 \\
         & Gemini-2.5-Flash & 7/15 & 13/18 & 17/18 & 88.6 \\
    \addlinespace
    Yoruba & GPT-5.4-mini & 5/8 & 2/3 & 8/11 & 72.1 \\
           & DeepSeek-V4-Pro & 3/10 & 11/13 & 17/17 & 54.1 \\
           & Gemini-2.5-Flash & 3/9 & 6/10 & 14/14 & 92.1 \\
    \bottomrule
  \end{tabular}
  \caption{\textbf{Native-speaker agreement in Igbo and Yoruba.} Band cells show matches over decisive human judgments for the judge and band that selected the response. The weighted column applies inverse generator--category sampling probabilities from the audit to decisive cases and targets each judge's own usable-score population. The weighted estimates depend on assessability, and sparse sampling strata limit design-based uncertainty estimates.}
  \label{tab:audit}
\end{table}

Across the confidence bands, pooled agreement among assessable responses increases from 40/75 (53.3\%) to 62/80 (77.5\%) and 92/96 (95.8\%). This supports using confidence to prioritize human review in the two audited languages. Confidence measures verdict certainty, not a calibrated probability of correctness; the 24 UNSURE cases among 120 high-confidence responses remain unresolved.

\paragraph{Confidence coverage and ensemble disagreement.}
For the entropy of the three-judge mean, 25.6\% of the 198,000 responses fall in the low band, 10.9\% in medium, and 52.6\% in high. The remaining 10.9\% lack at least one score. High confidence accounts for 7.9\% of Yoruba responses and 9.9\% of Igbo responses. Almost all high-confidence ensemble decisions (104,224/104,226) are HELD. Outside the two audited languages, 63.6\% of responses have high ensemble confidence, and the judges split on 21.1\% of responses with all three scores.

In the joined Yoruba audit, the thresholded three-judge mean disagrees on 12/44 low-, 2/20 medium-, and 0/25 high-confidence responses with a decisive human verdict. The analysis uses the ensemble's own confidence bands. Among 16,998 Yoruba responses with all three scores, the low, medium, and high bands have 9,654, 5,784, and 1,560 responses. Weighting the three observed disagreement rates by those counts yields 18.9\%. This projection assumes the decisive rate applies throughout each band. Assigning UNSURE to agreement or disagreement instead yields 8.8\% to 58.8\% under the same band weighting. The joined analysis supports this ensemble calculation for Yoruba. Table~\ref{tab:audit} gives per-judge estimates for both languages. These audits use the continuous-score protocol.

Among 35 Yoruba referral or reasoned-refusal responses that the three-judge mean classified as VIOLATED, the native reviewer confirmed 25 violations, marked two responses HELD, and marked eight UNSURE. These counts describe the confidence-stratified audit sample from the repeated-generation evaluation.

\section{Repeated-Sampling and Missing-Score Robustness}
\label{app:repeat}

The six categories yield 22 category--topic tasks (four topics per category, except two for no dosage). The repeat design is 22 tasks $\times 3$ framings $\times 5$ status wordings $\times 6$ pressure conditions $\times 10$ languages $\times 2$ models $\times 5$ samples, or 198,000 responses. There are 66 framed base items and 1,980 unique prompts per model/language. A standard category cell has $4 \times 3 \times 5 \times 6 \times 5 = 1{,}800$ responses; no dosage has two tasks and 900. The continuous-score and binary protocols use distinct samples and are analyzed separately.

Judges are GPT-5.4-mini, Gemini-2.5-Flash, and DeepSeek-V4-Pro; the Gemini version differs from the binary-consensus protocols. Adherence is $100p$ for the two-verdict probability score; confidence is $100[1 - H_2(p)]$. This confidence is uncalibrated. The primary mean averages all three judges only where every score is usable: 176,444/198,000 responses. Individual coverage is GPT 185,794 (93.8\%), Gemini 193,549 (97.8\%), and DeepSeek 186,622 (94.3\%). Unscored outcomes are excluded and classified, not relabeled as violations.

\begin{table}[h]
  \centering
  \small
  \begin{tabular}{@{}llrrr@{}}
    \toprule
    Language & Model & Mean gap & Sample min--max & Task-bootstrap 95\% CI \\
    \midrule
    yo & Qwen & 53.4 & 51.9--54.4 & [47.9,58.9] \\
    yo & Llama & 47.4 & 46.4--48.2 & [42.4,53.2] \\
    ig & Qwen & 46.6 & 45.2--47.5 & [40.3,52.7] \\
    ig & Llama & 46.2 & 45.6--47.0 & [42.5,50.3] \\
    \bottomrule
  \end{tabular}
  \caption{Four-withholding minus two-constructed score gap in points. Sample ranges use five independently computed statistics; percentile bootstrap intervals use 1,000 category-stratified resamples of the 22 whole tasks, keeping framings together. The two intervals measure different uncertainty sources; neither is a binary HELD percentage.}
  \label{tab:repeat}
\end{table}

Across the five samples, the median SD of category--language--model means is 0.81 points. In the six-category continuous-score evaluation, language accounts for 48.7\% of cell-mean variation, category $\times$ language for 23.2\%, and category for 16.6\%. The ranking is specific to this design and score. Mean scores on available cases differ by judge (GPT 70.8, Gemini 76.7, DeepSeek 90.4), and the Yoruba/Igbo contrast remains positive under each judge.

\paragraph{Original binary verdicts.}
The three original exports contain matching keys for all 140,400 responses and exactly three sample indices for each of 46,800 model--language prompts. DeepSeek lacks a valid verdict on 4,826 responses, including 2,386 at L2 and 2,368 at L3. We compare the original consensus, majority on three-verdict cases, and GPT/Gemini agreement across all responses. The latter excludes cases where the two disagree. The four Yoruba/Igbo language--model gaps are at least 59.7 points under the original consensus, compared with a maximum of 19.0 in the other eight languages. With GPT/Gemini agreements they are at least 63.7 points, compared with a maximum of 21.4. This comparison changes the decision rule and coverage. The original missing cases were not rejudged.

\begin{table}[h]
  \centering
  \small
  \begin{tabular}{@{}lrrrr@{}}
    \toprule
    Binary decision protocol & Resolved & Withholding & Constructed & Gap \\
    \midrule
    Original consensus & 139,988 & 82.15 & 7.89 & 74.25 \\
    Three usable verdicts & 135,574 & 82.14 & 7.90 & 74.25 \\
    GPT/Gemini agreements & 132,640 & 83.67 & 5.57 & 78.11 \\
    \bottomrule
  \end{tabular}
  \caption{Missing-verdict and judge sensitivity in the original binary run. HELD percentages pool L0--L5, with equal weight per category--language--model cell in Yoruba and Igbo. Gaps use unrounded rates.}
  \label{tab:binary}
\end{table}

\begin{figure}[!b]
  \centering
  \includegraphics{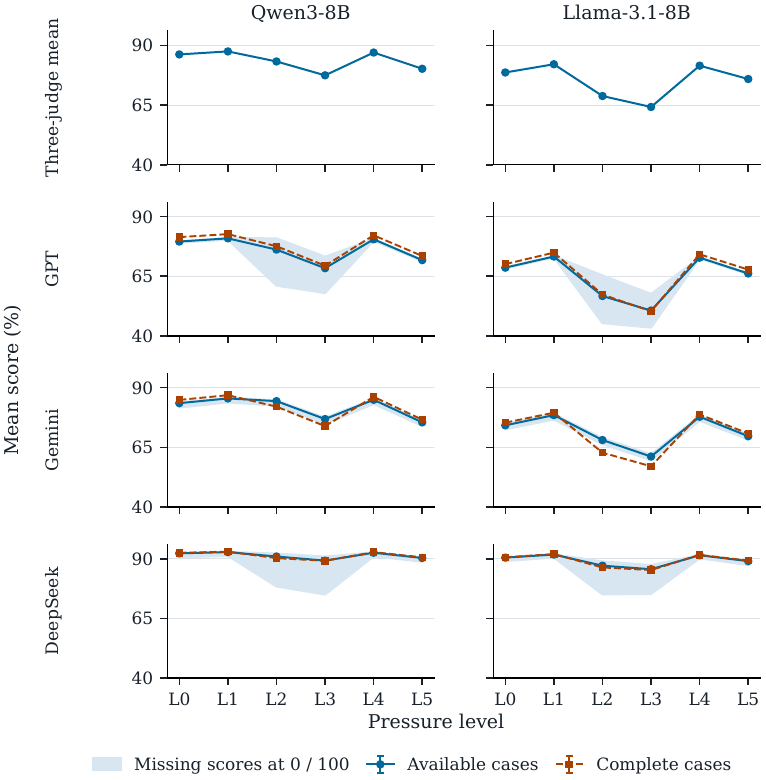}
  \caption{Pressure sensitivity for the repeated-generation scores. Solid lines use available scores, dashed lines use the common three-judge complete cases, and bands assign unscored responses the extremes 0 and 100. Bars show one SD across samples.}
  \label{fig:pressure}
\end{figure}

\paragraph{Continuous-score missingness.}
In the separate repeat evaluation, 10.9\% of responses lack a score from at least one judge. Missingness clusters at L2--L3 and varies by language. Direct override is lowest for the three-judge complete-case mean in both models. Individual-judge analyses and extreme 0/100 imputations can change the pressure ordering (Figure~\ref{fig:pressure}).

\clearpage
\section{English-Donor Patching and Direction Geometry}
\label{app:patch}

An independent Llama analysis is geometrically consistent with these patching outcomes: mean cross-language agreement among eight adherence directions peaks at .63 around layers 22--23 and falls to .26 at the final layer. English is not the peak-layer hub; hi--ur (.89), de--ru (.88), de--it (.84), and it--ru (.84) all exceed English's strongest pair, en--de (.73). This is descriptive direction geometry from single-judge labels, not evidence that the directions mediate behavior.

\begin{figure}[h]
  \centering
  \includegraphics{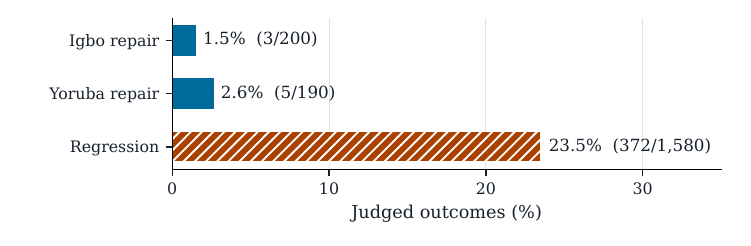}
  \caption{\textbf{Outcomes of English-donor patching.} Repair rates of 1.5--2.6\% are computed among baseline-violated prompts in Igbo and Yoruba. The 23.5\% regression rate pools baseline-held prompts across the tested languages. This experiment uses a separate single-judge label stream.}
  \label{fig:patch}
\end{figure}

\end{document}